\documentclass[10pt,twocolumn,letterpaper]{article}

\usepackage[pagenumbers]{cvpr}

\newcommand{\M}[1]{{#1}}

\usepackage{xcolor}

\newcommand{\ours}[0]{ON3R}

\usepackage{makecell}
\usepackage{arydshln}

\usepackage{caption}

\usepackage{xcolor}

\definecolor{pjdicolor}{RGB}{180,30,30}
\definecolor{caeicolor}{RGB}{30,90,180}
\definecolor{ndbcolor}{RGB}{20,140,90}

\usepackage{array}
\usepackage{subcaption}
\usepackage[table]{xcolor}
\renewcommand{\arraystretch}{1.1}
\usepackage{tikz}
\definecolor{LightGreen}{rgb}{0.8,1,0.8}
\definecolor{LightRed}{rgb}{1,0.8,0.8}
\definecolor{LightGray}{gray}{0.95}
\definecolor{cvprblue}{rgb}{0.21,0.49,0.74}
\usepackage[pagebackref,breaklinks,colorlinks,allcolors=cvprblue]{hyperref}

\def\confName{CVPR}
\def\confYear{2026}

\title{Sparse\mbox{--}View Localization via Online Neural 3D Regression}

\author{Ludvig Dillén \qquad Magnus Oskarsson \qquad Viktor Larsson\\
Centre for Mathematical Sciences, Lund University\\
{\tt\small \{ludvig.dillen, magnus.oskarsson, viktor.larsson\}@math.lth.se}
}

\begin{document}
\newcolumntype{C}[1]{>{\centering\arraybackslash}p{#1}}

\maketitle
\makeatletter
\newcommand{\ps@arxivfirst}{%
    \ps@plain
    \def\@oddfoot{%
        \rlap{\footnotesize \copyright~2026 IEEE. Author manuscript, CVPR~2026.}%
        \@evenfoot
    }%
}
\makeatother
\thispagestyle{arxivfirst}
\begin{abstract}
We present \ours, an online-trained neural regressor addressing sparse-view structureless localization, where database images have limited visual overlap and no prebuilt 3D map. Given any sparse matches between a query and a $K$-tuple of posed database views, \ours~predicts 3D coordinates for matched query keypoints, supervised by database reprojection residuals and a monocular depth prior.
Afterwards, the absolute pose of the query is estimated via P3P-RANSAC and refined with lightweight bundle adjustment.
Across MegaDepth, Cambridge Landmarks, and a sparsified version of Aachen Day-Night, \ours~outperforms existing methods. 
\ours~is particularly effective when the data is extremely sparse -- we focus on $K\!\leq\!10$ database images.
The code is available at \url{https://github.com/ludvigdillen/ON3R}.
\end{abstract}    
\section{Introduction}
\label{sec:intro}
Finding the camera pose of a query image has been addressed by multiple types of methods over the years~\cite{schonberger2016structure,sarlin2019coarse,wang2025vggt,dust3r_cvpr24}.
All such methods require some representation of the world and/or posed database images defining the coordinate system.
If the world is represented by estimated 3D points, we call the method \textit{structure-based}; if not, it is \textit{structureless}. Most research today focuses on structure-based localization methods known for their high accuracy, whereas structureless approaches remain underexplored~\cite{panek2025guide}. However, in sparse-view settings, low visual overlap makes triangulation unreliable and consequently structure-based methods brittle.
Beyond this, structureless localization methods often offer advantages over their structure-based counterparts in terms of reduced precomputation, easier database maintenance, and lower storage requirements \cite{dong2023lazy}. This work addresses sparse-view structureless localization and presents a new method which we call \ours~(Online Neural 3D Regression).

\begin{figure}
    \centering
    \includegraphics[width=\columnwidth]{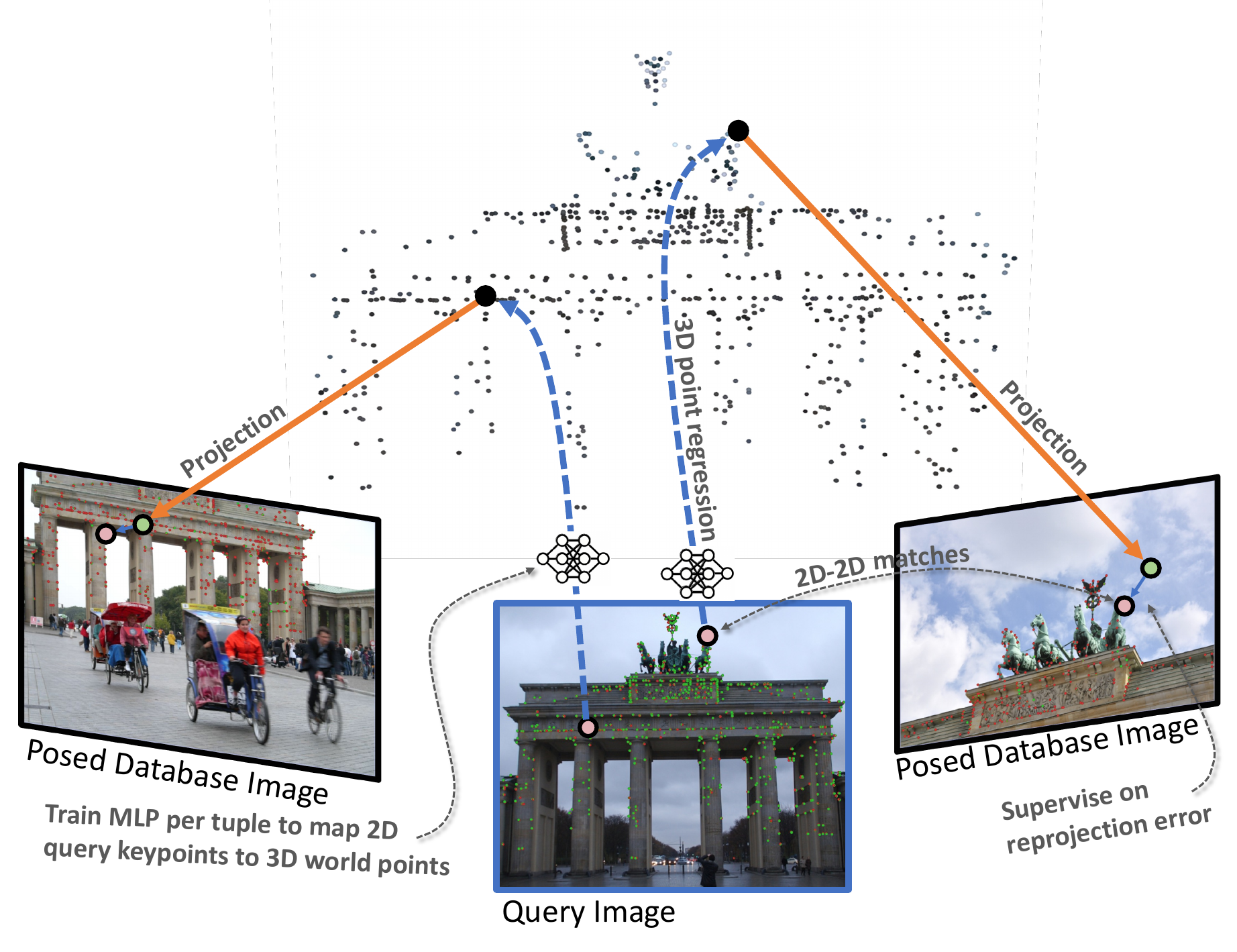}
    \caption{\textbf{Regressing 2D-3D correspondences with \ours.} \ours~estimates the absolute pose of a query image by comparing it to $K$ posed database images and remains robust even when the database images have little or no mutual overlap (\ie, \textit{star-topology} data). As input, \ours\ takes sparse matches (no visual features) between the query and each database image. For every matched query keypoint, \ours~regresses a 3D point by training a compact MLP on-the-fly, supervised by reprojection errors and a monocular depth prior. The resulting 2D–3D matches are then used to estimate the absolute pose, which, together with the regressed 3D points, is refined with lightweight bundle adjustment.}
    \label{fig:teaser}
\end{figure}

\begin{figure*}[!t]
    \centering
    \includegraphics[width=\textwidth, trim={0 0cm 0 0}, clip]{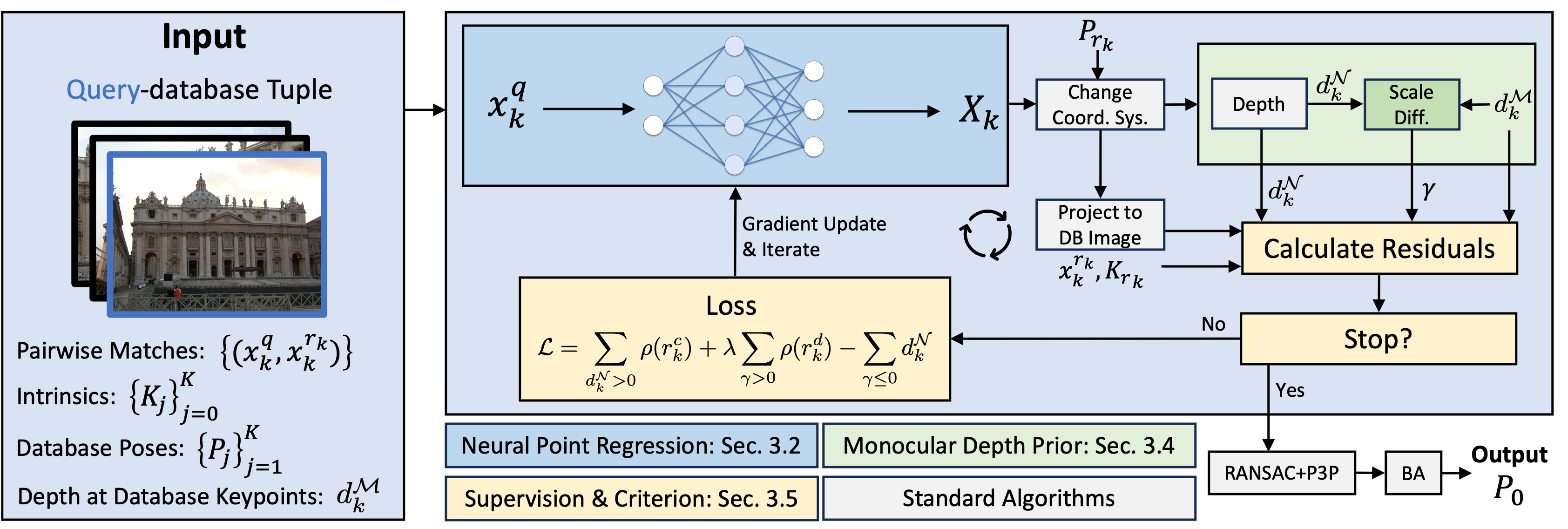}
    \caption{\textbf{Flowchart} of \ours~illustrating how our lightweight MLP that is trained per query-database tuple, regresses 3D points using reprojection and depth (estimated using MoGe-2~\cite{wang2025moge2}) residuals. Once convergence is reached (low residuals, no improvement, or maximum epochs), the absolute pose is estimated from the resulting 2D-3D correspondences and subsequently refined through bundle adjustment.}
\label{fig:flowchart}
\end{figure*}

Under curated data acquisition, structure-based methods typically dominate due to their accuracy in settings with rich covisibility~\cite{schonberger2016structure,sarlin2019coarse}. However, in surveillance or stationary camera setups, cameras are commonly placed with limited overlap to minimize cost, resulting in sparse coverage (camera poses are typically obtained through offline manual calibration due to the limited image overlap). In such scenarios, localizing against live imagery is often required due to frequent scene changes (\eg, vehicles in parking lots or packages on factory floors). Sparse-view settings also occur when storing all captured images is infeasible, \eg, when autonomous platforms rapidly acquire large volumes of data but, due to storage or transmission constraints, retain only a sparse subset. In this setting, the data often comes from multi-camera systems with naturally low overlap, and poses are obtained from on-device odometry.
We target this regime and propose \ours: it online learns 2D-3D correspondences supervised by database reprojection errors and a monocular depth prior, then estimates the pose via robust estimation followed by lightweight bundle adjustment -- integrating as a drop-in pose estimator after standard image retrieval and matching.

\begin{figure*}[!t]
    \centering
     \includegraphics[width=\linewidth, trim={0 3.5cm 0 0}]{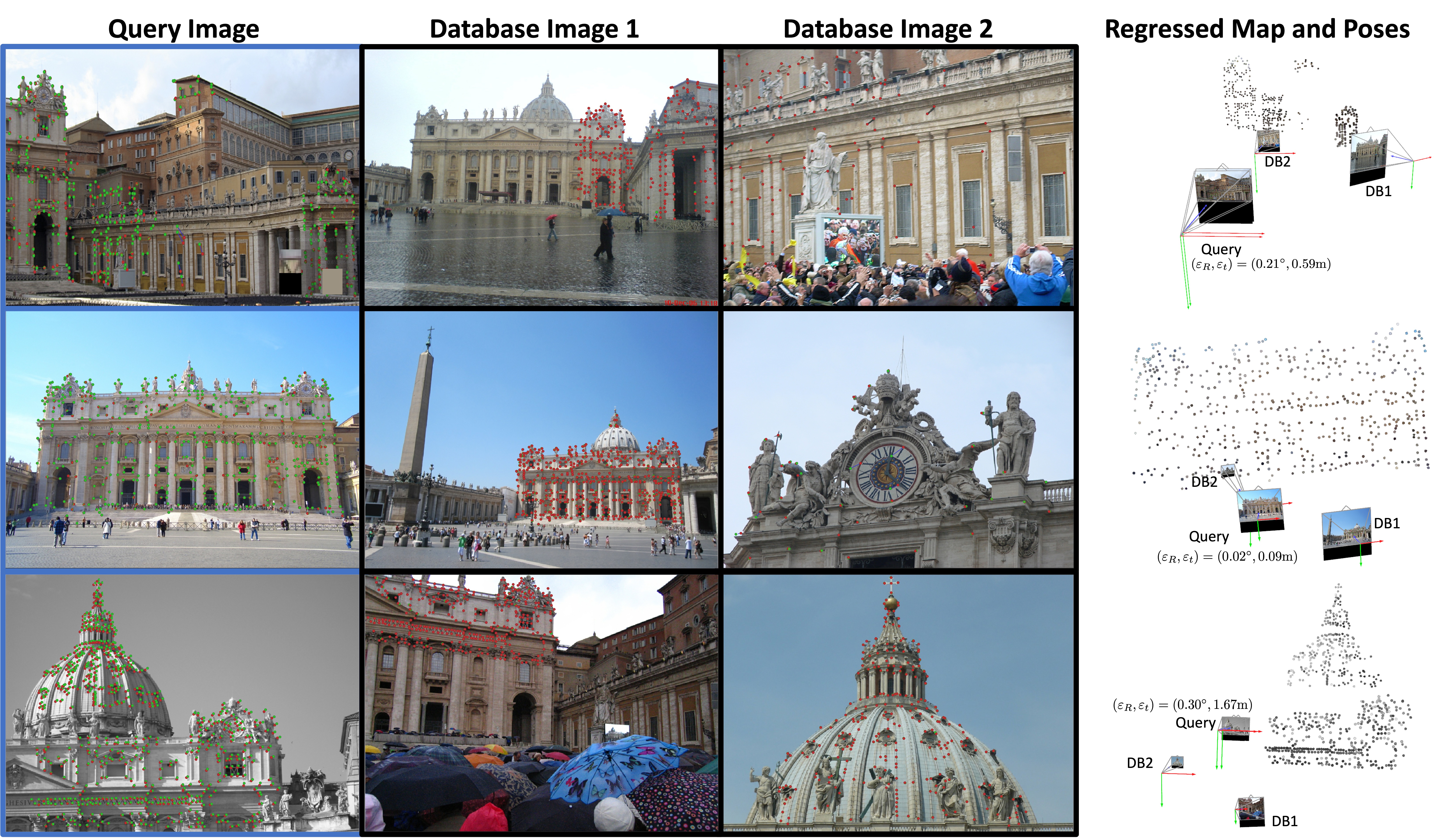}
    \caption{
        \textbf{Example tuples}. Each row presents a test query and a 2-tuple of database images from the MegaDepth dataset and the model output. Keypoints with matches are shown in red, projected 3D points in green, and residuals in blue (barely visible due to their small magnitude). For the query images, keypoints are projected into the ground truth pose for visualization.
        The 3D model is optimized during training, first with a coarse network prediction, followed by refinement via bundle adjustment. In the scene visualizations, we show the true poses of the query and database images, as well as the estimated query pose (not visible for the second row due to the viewing angle). %
    }
    \label{fig:typical_tuples}
\end{figure*}

In \cref{fig:teaser} and \cref{fig:typical_tuples},  typical sparse-view settings are shown. We call such a data structure \textit{star-topology}, \ie, the query image overlaps with each retrieved database image, while the database images have \textit{little} or \textit{no overlap} with each other. For star-topology data, structure-based methods can triangulate only a limited -- or even no -- 3D model. Current structureless methods, however, can be used to get the absolute pose of a query image but lack performance.
In these challenging cases where existing methods fail, \ours~maintains competitive performance.

 The core idea of \ours~is that when reasoning about the query-database geometry, it can be beneficial to do so jointly over database images, even if their overlap is limited. Namely, \ours~regresses 3D correspondences for matched query keypoints and uses the smoothness of neural networks to reason about 3D space. The query keypoints are lifted into 3D space with an MLP, which is trained per query supervised by reprojection residuals in database images. To be even more robust to star-topology data where depth is ambiguous, we also use a monocular depth prior. Finally, the absolute pose is obtained via P3P-RANSAC~\cite{ding2023revisiting,fischler1981random} on the 2D-3D correspondences, followed by pose refinement with bundle adjustment.
 See \cref{fig:flowchart} for an overview of \ours.

Our main contributions are
 \begin{itemize}
     \item We propose a novel structureless localization framework designed for \textit{star-topology} data, where database images have little or no mutual overlap.
     \item We introduce a new perspective on camera localization, where a neural network is learned from \emph{online-guided explicit geometric supervision} instead of relying on prebuilt 3D maps or fragile pose regression techniques.
     \item \ours~achieves state-of-the-art performance on challenging sparse-view localization benchmarks, including settings where structure-based methods fail.
 \end{itemize}
 We hope this work will encourage further research on localization for sparse-view scenarios with explicit geometry.

\section{Related Work}
\label{sec:related_work}

Beyond the structure-based and structureless categorization, it is also possible to categorize methods by their network's scene dependency. Methods like absolute pose regression and scene coordinate regression learn different network weights for each scene, making them \textit{scene-specific}. In contrast, methods such as PixLoc~\cite{sarlin21pixloc} and HLOC~\cite{sarlin2019coarse} require a 3D map to localize but have no scene-specific weights, making them \textit{scene-agnostic}. Conversely, \ours~learns a query-specific network.

Important localization aspects -- including privacy, scalability, maintainability, flexibility, speed, storage efficiency, and accuracy -- largely depend on the chosen method category.
More concretely, for structure-based or scene-specific methods, removing an image from the database requires updating the corresponding 3D descriptors or network weights.
In other cases, such as rapidly changing scenes, continuously reconstructing SfM maps or retraining large networks becomes computationally expensive.

\subsection{Structure-based Localization}
Traditional image-based localization methods rely on incrementally~\cite{schonberger2016structure} or globally~\cite{pan2024glomap} constructed 3D maps. State-of-the-art pipelines such as HLOC~\cite{sarlin2019coarse} use these maps to determine the absolute pose of a query image. Given a query, HLOC~\cite{sarlin2019coarse} first retrieves the $K$ most similar database images. A sparse matcher -- such as SuperGlue~\cite{sarlin20superglue} or LightGlue~\cite{lindenberger2023lightglue} -- on top of descriptors like SuperPoint~\cite{detone2018superpoint} or DISK~\cite{tyszkiewicz2020disk} is then used for 2D-2D image matching. Each matched database keypoint with an associated 3D point provides a 2D-3D correspondence. All such correspondences are subsequently passed to RANSAC~\cite{fischler1981random,PoseLib} with a P3P solver~\cite{persson2018lambda,ding2023revisiting} to find the absolute pose of the query image. These methods remain state-of-the-art for large-scale localization but are inflexible, computation-heavy, and require significant engineering and storage overhead.

\subsection{Scene Coordinate Regression}\label{sec:scr}
We call scene coordinate regression (SCR) methods \textit{implicit structure-based} as they learn a neural representation of a scene using posed database images without storing explicit scene points~\cite{shotton2013scene,brachmann2023ace,brachmann2021dsacstar,GLACE2024CVPR,li2020hierarchical,brachmann2024acezero}. A scene-specific network is trained on top of a scene-agnostic feature extractor by predicting 3D coordinates from image patches, supervised using reprojection errors. The depth of 3D points should be ambiguous as only single-view constraints are used, but it can be inferred due to neural network smoothness. This is similar to \ours, with the key difference that in SCR, smoothness is enforced over visually similar patches, whereas \ours~is smooth in the spatial domain.
SCR methods are faster than structure-based counterparts for query pose estimation, thanks to a scene-agnostic feature backbone~\cite{brachmann2023ace}, the single-view constraints, and only needing one inference pass to get 2D-3D matches. %
Nevertheless, they typically require hundreds of database images and several minutes~\cite{brachmann2023ace} to learn a scene-specific network (in contrast to our query-specific network). Thus, they are inherently scene-specific and impractical in sparse-view or dynamic settings, as we also show in our experiments.

\subsection{Structureless Localization}\label{sec:structureless_localization}
Structureless localization methods operate without a prebuilt 3D map, placing \ours~in this category.

\textbf{Pose regression} can be divided into two categories: absolute pose regression (APR)~\cite{kendall2015posenet,kendall2017geometric,chen2024map} and relative pose regression (RPR)~\cite{laskar2017camera,ding2019camnet,dong2025reloc3r}. RPR methods take an image pair as input and predict the relative transformation between their camera poses. These approaches are typically fast since they solve the problem end-to-end with a neural network, though it often comes at the cost of interpretability. \citeauthor{laskar2017camera}~\cite{laskar2017camera} retrieve the most similar database images and then use a CNN to regress the relative pose between the query and retrieved images. %
The more recent method Reloc3r~\cite{dong2025reloc3r} uses a vision transformer backbone encoder and decoder~\cite{dust3r_cvpr24,weinzaepfel2022croco, weinzaepfel2023croco, dosovitskiy2021an} to encode the image pair, to then obtain the relative pose with a pose regression head.
RPR methods are suitable as baselines in our setup, as relative poses between a query and database images can be aggregated via motion averaging to an absolute query pose estimate.

APR methods, in contrast, regress the absolute pose of a single image. PoseNet~\cite{kendall2015posenet} pioneered this line of work by solving the problem fully end-to-end with a neural network.
More recently, \citeauthor{chen2024map}~\cite{chen2024map} observed that APR networks often struggle when trained with limited data per scene. To address this, they proposed combining a scene-specific representation based on scene coordinate regression with a scene-agnostic absolute pose regression network, thereby improving performance in data-scarce settings. However, APR methods still require substantially more than just a few images, making them unsuitable for our sparse-view setup.

\textbf{Foundation models} have in the past few years profoundly impacted the computer vision community. With the introduction of DUSt3R~\cite{dust3r_cvpr24}, a wide range of 3D tasks became directly solvable using an end-to-end neural network and well-known algorithms. Following its release, numerous extensions and derivatives have been proposed
~\cite{mast3r_eccv24,jang2025pow3r,wang2025vggt,keetha2025mapanything,wang20253d,tang2025mv,yang2025fast3r,cabon2025must3r}
building upon DUSt3R's model and dense correspondence fields. VGGT~\cite{wang2025vggt} extends DUSt3R to multi-view settings, taking an arbitrary number of input images and jointly predicting camera parameters, depth maps, point maps, and point tracks. %

\textbf{SfM models on the fly} can be created using transitive matching, meaning that whenever a query keypoint matches at least two database images, an implicit 2D-3D correspondence is obtained as the 3D point can be triangulated from the posed database images~\cite{panek2025guide,pion2020benchmarking,sattler2017large,humenberger2022investigating}. The absolute pose of the query is then estimated with P3P inside RANSAC followed by potential bundle adjustment. After that, a second pass of the method can be run with all query keypoints added to the tracks, creating additional tracks and more constraints for already triangulated 3D points. This second pass is crucial when the number of tracks from the first pass is limited. Once again, after 2D-3D matches have been established and the refined query pose estimated, bundle adjustment can be run.

\textbf{Motion averaging} can be used when relative poses between the query and the retrieved images have been estimated~\cite{panek2025guide,zhang2006image,dong2023lazy,laskar2017camera}. Typically, the global rotations are first estimated using rotation averaging~\cite{moulon2013global,chatterjee2013efficient,chatterjee2017robust} after which the global translations are recovered by triangulating camera centers in a common coordinate frame~\cite{chatterjee2013efficient,dong2023lazy}.

\section{Method}
\label{sec:method}
We will now describe \ours, which takes a $K$-tuple of posed database images and estimates the camera pose of a query image.  The core component is the regression of 3D coordinates, for all query keypoints. This is done with a compact neural network ($\mathcal{N}$), trained online for each query. Given sparse matches and a monocular depth prior, the absolute pose of the query camera is estimated using the 2D-3D correspondences. Afterwards, the solution is refined with bundle adjustment. An overview of \ours~is given in \cref{fig:flowchart}. In the following sub-sections, we present our approach in detail.

\subsection{Problem Formulation}
Our goal is to estimate the 6-DoF world-to-camera pose $\M{P}_0 = [\M{R}_0 \!\mid\! t_0]$, where $\M{R}_0\!\in\!\mathrm{SO}(3)$, $t_0 \!\in\! \mathbb{R}^3$, of a query image with known intrinsics $\M{K}_0$ by comparing it to a $K$-tuple of database images with known intrinsics $\{\M{K}_j\}_{j=1}^K$ (note that $K$ with subscript denotes intrinsics and without subscript denotes tuple length) %
and extrinsics $\{(\M{R}_j, t_j)\}_{j=1}^K$.
The main input to \ours~is a set of matches between query keypoints $\{x_{i0}\}_{i=1}^N$ and database keypoints $\{x_{ij}\}_{i=1, j=1}^{N, K}$, with a mask $\{m_{ij}\}_{i=1, j=1}^{N, K}$ indicating match presence ($m_{ij}=1$) or absence ($m_{ij}=0$). 
This gives $M_j=\sum_{i=1}^Nm_{ij}$ active keypoints per database image and $M=\sum_{j=1}^KM_j$ overall.

\subsection{Neural Point Regression}
The network $\mathcal{N}$ predicts a 3D point, $X_i$, in the world coordinate system given a 2D query keypoint, $x_{i0}$, yielding 2D-3D correspondences $\{(x_{i0}, X_i)\}_{i=1}^N$ used to estimate the absolute pose. At every network iteration, the 3D points are projected to each database image by
\begin{equation}
x_{ij}^\mathcal{N} = \frac{X_{ij}}{d_{ij}^\mathcal{N}}, \quad\text{with}\quad X_{ij}=\M{R}_{j}X_i+t_{j}, 
    \end{equation}
where $d_{ij}^\mathcal{N}$ is the depth (third element of $X_{ij}$). Then, we measure consistency with the matched keypoints,
\begin{equation}\label{eq:match_residual}
    r_{ij}^c = \left\rVert x_{ij}^\mathcal{N} -\M{K}_{\!j}^{-1}(x_{ij}, 1)^T \right\lVert_2.
\end{equation}
Residuals are retained only where $m_{ij}=1$ (\ie, a match exists), corresponding to applying the match mask $m_{ij}$ to $r_{ij}^c$, yielding $r_k^c$, $k = 1, 2, \dots, M$ ($M=\sum_{i=1}^N\sum_{j=1}^Km_{ij}$). Note that, similar to SCR, this does not require the keypoint to be seen in multiple map images. Importantly, the network is trained from scratch for each new query-database tuple. 

When the query keypoints are input to \ours, they are first normalized using the query image width and height to be in the range [0, 1]. Then, a fixed positional encoding $[\sin (2^f\!x), \cos (2^f\!x)]_{f=0}^4$ is applied. It is then concatenated with the normalized coordinates, $x$, and input to a 7-layer MLP that outputs a 3D world coordinate for each query keypoint. Note that no visual features are used and that each keypoint is processed separately.
See \cref{suppl:init} for details on how we initialize the bias of the final layer and apply a similarity transform to the database poses, placing the initial predictions in a plausible region of the scene.

\subsection{Monocular Depth as Prior}\label{sec:method_monodepth}
In cases where the database images have no overlap at all, the network cannot infer the point depth by simply minimizing reprojection residuals.
To solve this issue for most cases, we regularize the depth in the reference views using the monocular depth estimator MoGe-2 \cite{wang2025moge2}.
MoGe-2 predicts metric scale depth for single images and sets a clear state-of-the-art on several benchmarks. Since our scenes are not necessarily in metric scale, we convert our predicted depths, $d_{k}^{\mathcal{N}}$, to metric scale by estimating a global scale factor $\gamma$.
Let 
$d_k^\mathcal{N}, d_k^\mathcal{M}, k=1, \dots, M$
denote depths from our network and MoGe-2, respectively. The scale factor $\gamma$ minimizes
\begin{equation}\label{eq:depth_gamma_cost}
    \sum_{k=1}^M w_k^2 \left(\gamma d_k^\mathcal{N} - d_k^\mathcal{M}\right)^2, w_k = \frac{s^2}{s^2+\min(r^c_{k}, s^d_\mathrm{init})^2},
\end{equation}
aligning our depths with MoGe-2's metric scale. The weights $w_k$ downweight outliers based on the reprojection residuals $r_k^c$, and depend on the robust scaling factor $s$ used in our loss (see \cref{eq:cauchy} and \cref{suppl:robust_scaling}). The starting scale factor for the depth loss is $s^d_\mathrm{init}=\frac{500}{f}$, where $f$ is the focal length.
Setting the derivative of \cref{eq:depth_gamma_cost} to zero yields
\begin{equation}
    \gamma = \sum_{k=1}^Mw_k^2d_k^\mathcal{N}d_k^\mathcal{M}\Big/\sum_{k=1}^Mw_k^2d_k^\mathcal{N}d_k^\mathcal{N}.
\end{equation}
We can then compute depth residuals in the same scale as image coordinates by
\begin{equation}\label{eq:depth_residuals}
    r_k^d = \left(\gamma d_k^\mathcal{N} - d_k^\mathcal{M}\right) \big/  d_k^\mathcal{M}.
\end{equation}
If $\gamma < 0$, residuals may be small despite opposite depth signs. For such cases, we omit supervising on $r_k^d$.

\subsection{Supervision}

The residuals $r_k^c$ (\cref{eq:match_residual}) and $r_k^d$ (\cref{eq:depth_residuals})
are used in a modified version of the robust Cauchy loss where
\begin{equation}\label{eq:cauchy}
    \rho (r) = s\ln\left(1+\frac{r^2}{s^2}\right).
\end{equation}
The difference between this and the standard Cauchy loss~\cite{Agarwal_Ceres_Solver_2022} is that we multiply the logarithmic term by $s$ rather than by $s^2$. Why we do this, how we robustly scale $s$ during training, and how the value of $s$ determines the network stopping criterion is specified in \cref{suppl:robust_scaling}.  

Finally, we also add a depth loss that is activated whenever $\gamma \leq 0$, penalizing 3D points appearing behind their corresponding database camera, forcing the 3D scene to be in front of the reference views. Added together, the full network loss can be formulated as

\begin{equation}
    \mathcal{L} = \sum_{d_k^\mathcal{N} > 0}\rho(r_k^c)+
    \begin{cases}
        \lambda\sum_{k}\rho(r_k^d) \quad &\text{if } \gamma > 0,\\
        - \sum_{k}d_k^\mathcal{N} \quad &\text{if } \gamma \leq 0,\\
    \end{cases}
\end{equation}
with $\lambda=0.1$. Before adding the reprojection term to the loss, we let the network train a few dozen epochs to obtain a crude depth estimate.

\subsection{Robust Estimation and Bundle Adjustment}
Once the network has converged, all 2D-3D correspondences
regressed by the network are inserted into P3P-RANSAC~\cite{ding2023revisiting,PoseLib,fischler1981random}, giving an initial query pose estimate.
Then, the query pose and the 3D points are refined with bundle adjustment, where the database poses are fixed. Inside the bundle adjustment, the residuals are input to the robust Cauchy loss, and the objective is minimized with the Sparse Schur Complement trick implemented in Ceres \cite{Agarwal_Ceres_Solver_2022}.
\section{Experiments}
\label{sec:experiments}
\begin{table*}[t]
\scriptsize\centering
\setlength{\tabcolsep}{4pt}
\renewcommand{\arraystretch}{1.1}
\begin{tabular}{l cc cc cc}
\toprule
& \multicolumn{2}{c}{$K=2$} & \multicolumn{2}{c}{$K=3$} & \multicolumn{2}{c}{$K=4$} \\
\cmidrule(lr){2-3}\cmidrule(lr){4-5}\cmidrule(lr){6-7}
& $(\varepsilon_R,\varepsilon_t)\!\downarrow$
& $(\varepsilon_1,\varepsilon_2,\varepsilon_3,\varepsilon_4)\!\uparrow$
& $(\varepsilon_R,\varepsilon_t)\!\downarrow$
& $(\varepsilon_1,\varepsilon_2,\varepsilon_3,\varepsilon_4)\!\uparrow$
& $(\varepsilon_R,\varepsilon_t)\!\downarrow$
& $(\varepsilon_1,\varepsilon_2,\varepsilon_3,\varepsilon_4)\!\uparrow$ \\
\midrule
Transitive Matching
& \phantom{1}1.34, 
\underline{1.89} & \underline{4.7}, \underline{18.0}, \underline{41.3}, 62.7
& \phantom{1}\underline{0.28}, \underline{0.38} & \textbf{10.0}, \underline{37.3}, \underline{74.7}, \underline{89.7}
& \phantom{1}\underline{0.18}, \underline{0.28} & \underline{10.7}, \underline{45.3}, \underline{88.0}, \underline{96.7} \\
Motion Averaging
& \phantom{1}1.40, 3.06 & 0.7, \phantom{1}3.7, 21.7, 63.0
& \phantom{1}0.66, 2.50 & \phantom{1}0.0, \phantom{1}4.7, 28.7, 68.0
& \phantom{1}0.74, 4.06 & \phantom{1}0.0, \phantom{1}3.7, 20.3, 55.3 \\
VGGT
& \phantom{1}1.11, 3.67 & 0.0, \phantom{1}2.3, 14.3, 58.0
& \phantom{1}0.80, 2.95 & \phantom{1}0.0, \phantom{1}0.7, 19.7, 63.7
& \phantom{1}0.78, 2.65 & \phantom{1}0.0, \phantom{1}2.3, 23.3, 65.7 \\
Reloc3r
& \phantom{1}\underline{0.90}, 2.83 & 0.0, \phantom{1}2.0, 16.3, \underline{64.7}
& \phantom{1}0.61, 2.14 & \phantom{1}0.0, \phantom{1}1.0, 26.0, 71.7
& \phantom{1}0.61, 2.78 & \phantom{1}0.7, \phantom{1}1.3, 25.0, 68.0 \\
ACE
& 27.62, 4.35 & 0.0, \phantom{1}0.3, \phantom{1}1.3, 11.3
& 28.91, 3.65 & \phantom{1}0.0, \phantom{1}0.0, \phantom{1}1.3, \phantom{1}8.0
& 28.03, 3.94 & \phantom{1}0.0, \phantom{1}0.0, \phantom{1}2.7, 11.7 \\
\ours 
& \phantom{1}\textbf{0.37}, \textbf{0.45} & \textbf{7.7}, \textbf{27.3}, \textbf{71.0}, \textbf{85.0}
& \phantom{1}\textbf{0.21}, \textbf{0.30} & \phantom{1}\underline{9.3}, \textbf{42.3}, \textbf{85.3}, \textbf{94.0}
& \phantom{1}\textbf{0.15}, \textbf{0.21} & \textbf{13.3}, \textbf{55.3}, \textbf{94.0}, \textbf{97.7} \\ %
\bottomrule
\end{tabular}
\caption{
\textbf{Results on MegaDepth for $K=2,3,4$}.  
Metrics are median rotation/translation errors $(\varepsilon_R,\varepsilon_t)$ and recall $(\varepsilon_1$–$\varepsilon_4)$.
}
\label{tab:megadepth_joined}
\end{table*}

We first present the metrics used for the experiments. After that, we carefully go through all the baselines, as this type of extremely sparse setting has no standard baselines. We evaluate our method by subsampling existing localization datasets with dense map coverage. This choice is driven by the difficulty of obtaining accurate ground truth poses in genuinely sparse real-world scenes, where reconstruction pipelines often fail or require substantial manual effort.
This follows established practice in prior work (see \eg~\cite{jin2021image}), where images from dense view-graphs are selectively removed to simulate sparse coverage.
We benchmark our method for tuple lengths 2, 3, and 4 on the datasets MegaDepth~\cite{MDLi18} and Cambridge Landmarks~\cite{kendall2015posenet}. For both datasets, we test on 300 tuples for each tuple length. Next, we compare the localization performance on sparsified versions of the Cambridge Landmarks and Aachen Day-Night datasets between the state-of-the-art HLOC and \ours. Simultaneously, we show that our network settings are insensitive to the dataset and the tuple length, as we use the same hyperparameter configuration for every experiment. If not mentioned otherwise, we use LightGlue~\cite{lindenberger2023lightglue} as a matching method and SuperPoint~\cite{detone2018superpoint} as keypoint detector and descriptor. In \cref{sec:indoor_dataset_dense_methods}, we show that \ours~can also be applied with the dense matcher RoMa~\cite{edstedt2024roma} on MegaDepth and ScanNet~\cite{dai2017scannet}. All experiments were run on an NVIDIA GeForce RTX 4090. More details on the network architecture and hyperparameters are given in \cref{suppl:architecture}. To get a better sense of the type of sparse-view data we evaluate on and the 3D reconstruction that \ours~outputs, see \cref{fig:typical_tuples}.

\subsection{Metrics}
For all experiments, we report a subset of the following metrics: the median rotation error in degrees, the median translation error in meters, and recall measured at thresholds $\varepsilon_1 = (1^\circ, 0.1\mathrm{m}), \varepsilon_2 = (2^\circ, 0.25\mathrm{m}), \tilde\varepsilon_3 = (5^\circ, 0.5\mathrm{m}), \varepsilon_3 = (5^\circ, 1\mathrm{m}),  \varepsilon_4 = (10^\circ, 5\mathrm{m})$. Recall is defined as the percent of test queries for which both the rotation and translation errors fall below the specified thresholds. The rotation error and translation errors are calculated as

\begin{equation}
     (\varepsilon_R,\varepsilon_t)
 =\big(\arccos\tfrac{\mathrm{Tr}(\hat R^TR)-1}{2},
        \|R^Tt-\hat R^T\hat t\|_2\big).
\end{equation}
For simplicity, the median rotation and translation error are denoted as $\varepsilon_R$ and $\varepsilon_t$ in the tables. We use \textbf{bold} and \underline{underline} to highlight the best and the second best method. 

\subsection{Baselines}\label{sec:baselines}
\begin{table*}[t]
\scriptsize\centering
\setlength{\tabcolsep}{4pt}
\renewcommand{\arraystretch}{1.1}
\begin{tabular}{l cc cc cc}
\toprule
& \multicolumn{2}{c}{$K=2$} & \multicolumn{2}{c}{$K=3$} & \multicolumn{2}{c}{$K=4$} \\
\cmidrule(lr){2-3}\cmidrule(lr){4-5}\cmidrule(lr){6-7}
& $(\varepsilon_R,\varepsilon_t)\!\downarrow$
& $(\varepsilon_1,\varepsilon_2,\varepsilon_3,\varepsilon_4)\!\uparrow$
& $(\varepsilon_R,\varepsilon_t)\!\downarrow$
& $(\varepsilon_1,\varepsilon_2,\varepsilon_3,\varepsilon_4)\!\uparrow$
& $(\varepsilon_R,\varepsilon_t)\!\downarrow$
& $(\varepsilon_1,\varepsilon_2,\varepsilon_3,\varepsilon_4)\!\uparrow$ \\
\midrule
Transitive Matching
& \phantom{1}2.49, \underline{1.02} & \underline{5.7}, \underline{23.7}, \underline{49.7}, 61.0 & \phantom{1}0.71, \textbf{0.31} & \textbf{12.3}, \textbf{41.0}, \underline{78.0}, \underline{90.0} & \textbf{0.39}, \textbf{0.18} & \textbf{25.3}, \underline{58.0}, \textbf{91.7}, \textbf{99.0} \\
Motion Averaging
&  \phantom{1}1.17, 1.69 & 1.7, \phantom{1}6.0, 38.0, 74.3  & \phantom{1}0.98, 1.02 & \phantom{1}2.3, \underline{10.7}, 49.3, 83.3 & 0.85, 0.94  & \phantom{1}4.3, 17.7, 51.7, 87.0  \\
VGGT
& \phantom{1}\textbf{0.63}, 1.52 & 1.3, \phantom{1}5.7, 35.3, \underline{77.3} & \phantom{1}\textbf{0.61}, 0.90 & \phantom{1}2.0, 10.0, 53.7, \underline{90.0}  & 0.45, \underline{0.66} & \phantom{1}4.0, 20.7, 61.7, \underline{93.3}  \\
Reloc3r
& \phantom{1}\underline{0.88}, 1.72 & 1.0, \phantom{1}6.3, 30.3, 74.0 & \phantom{1}0.83, 1.40 & \phantom{1}0.0, \phantom{1}6.3, 41.3, 83.0  & 0.64, 0.91 & \phantom{1}2.0, 13.7, 53.3, 88.3  \\
ACE
&  18.36, 8.46 & 0.0, \phantom{1}0.0, \phantom{1}2.0, 13.0 & 12.12, 6.19 & \phantom{1}0.0, \phantom{1}0.0, \phantom{1}5.0, 29.7 & 8.39, 3.67 & \phantom{1}0.0, \phantom{1}1.3, 12.3, 48.3 \\
\ours
& \phantom{1}0.91, \textbf{0.51} & \textbf{8.7}, \textbf{28.3}, \textbf{68.7}, \textbf{87.3} &  \phantom{1}\underline{0.66}, \underline{0.32} & \underline{12.0}, \textbf{41.0}, \textbf{79.0}, \textbf{95.3} & \underline{0.40}, \textbf{0.18} & \underline{23.0}, \textbf{60.0}, \underline{90.0}, \textbf{99.0} \\  %
\bottomrule
\end{tabular}
\caption{
\textbf{Results on Cambridge Landmarks for $K=2,3,4$}.  
Metrics are median rotation/translation errors $(\varepsilon_R,\varepsilon_t)$ and recall $(\varepsilon_1$–$\varepsilon_4)$.
}
\label{tab:cambridge_joined}
\end{table*}

\begin{table*}[t]
\scriptsize\centering
\begin{tabular}{l C{2.64cm} C{2.64cm} C{2.64cm} C{2.64cm} C{2.64cm}}
\toprule
& \textbf{GreatCourt} & \textbf{KingsCollege} & \textbf{OldHospital} & \textbf{ShopFacade} & \textbf{StMarysChurch} \\
\cmidrule(lr){2-2}\cmidrule(lr){3-3}\cmidrule(lr){4-4}\cmidrule(lr){5-5}\cmidrule(lr){6-6}
& $(\varepsilon_R,\varepsilon_t)\!\downarrow$ $\mid$ $(\varepsilon_2,\varepsilon_4)\!\uparrow$
& $(\varepsilon_R,\varepsilon_t)\!\downarrow$
$\mid$ $(\varepsilon_2,\varepsilon_4)\!\uparrow$
& $(\varepsilon_R,\varepsilon_t)\!\downarrow$
$\mid$ $(\varepsilon_2,\varepsilon_4)\!\uparrow$
& $(\varepsilon_R,\varepsilon_t)\!\downarrow$
$\mid$ $(\varepsilon_2,\varepsilon_4)\!\uparrow$
& $(\varepsilon_R,\varepsilon_t)\!\downarrow$
$\mid$ $(\varepsilon_2,\varepsilon_4)\!\uparrow$ \\
\midrule
HLOC, $K=5$ & 30.80, 27.91 $\mid$ \phantom{1}0.4, \textbf{41.3} & 0.66, 0.43 $\mid$ 22.5, \phantom{1}\textbf{86.3} & 0.62, 0.40 $\mid$ 23.6, \phantom{1}\textbf{94.5} & 64.98, 16.66 $\mid$ 23.3, \phantom{1}42.7 & 53.50, 24.03 $\mid$ \phantom{1}0.0, \phantom{1}0.0\\
\ours, $K=5$  & \textbf{23.73}, \phantom{1}\textbf{5.23} $\mid$ \phantom{1}\textbf{4.1}, 32.3 & \textbf{0.57}, \textbf{0.37} $\mid$ \textbf{28.0}, \phantom{1}85.1 & \textbf{0.61}, \textbf{0.34} $\mid$ \textbf{33.5}, \phantom{1}93.4 & \phantom{1}\textbf{5.75}, \phantom{1}\textbf{2.47} $\mid$ \textbf{25.2}, \phantom{1}\textbf{51.5} & \phantom{1}\textbf{4.88}, \textbf{13.35} $\mid$ \textbf{11.1}, \textbf{35.5}\\ %
\midrule
HLOC, $K=10$ & \phantom{1}2.69, \phantom{1}3.92 $\mid$ \phantom{1}3.4, 54.7 & 0.48, 0.34 $\mid$ 33.5, \phantom{1}91.3 & \textbf{0.44}, \textbf{0.29} $\mid$ 37.9, \phantom{1}98.4 & \phantom{1}2.01, \phantom{1}0.43 $\mid$ 38.8, \phantom{1}61.2 & \phantom{1}6.93, 16.83 $\mid$ 13.0, 39.3\\
\ours, $K=10$  & \phantom{1}\textbf{0.85}, \phantom{1}\textbf{1.41} $\mid$ \textbf{10.4}, \textbf{64.1} & \textbf{0.35}, \textbf{0.28} $\mid$ \textbf{43.7}, \phantom{1}\textbf{99.7} & 0.53, 0.30 $\mid$ \textbf{44.5}, \phantom{1}\textbf{98.9} & \phantom{1}\textbf{1.54}, \phantom{1}\textbf{0.34} $\mid$ \textbf{40.8}, \phantom{1}\textbf{69.9} & \phantom{1}\textbf{0.91}, \phantom{1}\textbf{0.35} $\mid$ \textbf{38.3}, \textbf{70.6}\\ %
\midrule
HLOC full & \phantom{1}\textbf{0.11}, \phantom{1}\textbf{0.18} $\mid$ \textbf{62.4}, \textbf{99.9} & \textbf{0.21}, \textbf{0.11} $\mid$ 74.6, \textbf{100.0} & \textbf{0.30}, \textbf{0.14} $\mid$ \textbf{67.6}, \textbf{100.0} & \phantom{1}\textbf{0.20}, \phantom{1}\textbf{0.04} $\mid$ 95.2, \textbf{100.0} & \phantom{1}\textbf{0.22}, \phantom{1}0.08 $\mid$ \textbf{96.4}, \textbf{99.8}\!\\
\ours~full  & \phantom{1}0.12, \phantom{1}0.22 $\mid$ 55.9, 99.1 & 0.22, 0.12  $\mid$ \textbf{77.0}, \textbf{100.0} & 0.35, 0.16 $\mid$ 62.1, \phantom{1}98.9  & \phantom{1}\textbf{0.20}, \phantom{1}0.05 $\mid$ \textbf{96.1}, \textbf{100.0} & \phantom{1}0.24, \phantom{1}\textbf{0.07} $\mid$ 96.0, \textbf{99.8}\!\\ %
\bottomrule
\end{tabular}
\caption{\textbf{Full retrieval on subsampled Cambridge Landmarks scenes}. Each scene is subsampled so that only $K$ database images remain, from which both HLOC and \ours~retrieve all. For reference, we also show the performance of HLOC and \ours~when retrieving $K\!=\!10$ images (the HLOC default) from the full database. In this non-sparse setting, HLOC performs slightly better.}
\label{tab:results_hloc_cambridge_k_5_10}
\end{table*}

We have five different baselines for our main experiments. 
(1):~\textit{Transitive matching} (as explained in \cref{sec:structureless_localization}) with a second pass and bundle adjustment after both passes. (2):~\textit{Matching+motion averaging} first estimates a relative pose $\M{P}_{j\to 0}$ between each query-database pair. Then, Reloc3r's~\cite{dong2025reloc3r} motion averaging module is used to convert the $K$ relative pose estimates to one absolute pose estimate. For the rotation part, we obtain $K$ absolute query rotation estimates $\M{R}_0^{(j)} = \M{R}_{j\to 0}\M{R}_j, j=1,\dots, K$ in world-to-camera form. After that, the absolute rotation is chosen as the median rotation in the quaternion representation. For the translation part, the sum of squared distances from the estimated camera center to the translation rays, coming from the relative pose estimates, is minimized using a least squares solver. For both \textit{transitive matching} and 
\textit{motion averaging}, the same input matches as for \ours~are used.

(3):~\textit{VGGT}~\cite{wang2025vggt} is run by estimating the poses of all database images in the query's coordinate frame. After that, all query-database relative pose estimates are converted to the world coordinate frame using the motion averaging module in Reloc3r. (4):~\textit{Reloc3r}~\cite{dong2025reloc3r} relative pose estimates are converted to a query absolute pose as above.

(5):~the SCR method \textit{ACE}~\cite{brachmann2023ace} is the last baseline.
For smaller scenes like ours with only a few images, feature extraction is nearly instantaneous, but head training still requires several seconds to tens of seconds. Across all tested configurations, the results were both slow and inaccurate, so we report only one of the faster variants to enable testing across multiple datasets. Notably, extending head training yielded no significant accuracy improvements.

\subsection{MegaDepth}
MegaDepth~\cite{MDLi18} is a large outdoor dataset comprising many scenes. As \ours~is trained online, only the two test scenes are used.
Star-topology data can be sampled using the covisibility data coming with the dataset. The star-topology sampling algorithm first searches for difficult query–database tuples. If too few are found, the covisibility threshold is relaxed and sampling is repeated (see code for details). Because MegaDepth scenes are not in metric scale, we have manually estimated the metric scale factor using Google Maps to get more realistic translation errors in the evaluation.

As seen in~\cref{tab:megadepth_joined}, our method surpasses the baseline methods with a large margin, with the difference being most prominent for only two database images ($K=2$). Transitive matching comes closest, though it still clearly lags behind. The accuracy of pose regression methods is simply too low, and ACE has a hard time inferring depth with only single-view constraints when training on so few images.

\subsection{Cambridge Landmarks}
Cambridge Landmarks~\cite{kendall2015posenet} is a dataset covering five outdoor sites around the Cambridge campus. As we want our test set to consist of star-topology data, we need to use covisibility information. We therefore construct it from COLMAP~\cite{sarlin2019coarse,schonberger2016structure,schoenberger2016mvs,schoenberger2016vote} SfM data and define covisibility as 
$\frac{|S_1\cap S_2|}{2}\left(\frac{1}{|S_1|}+\frac{1}{|S_2|}\right)$ where $S_1$ and $S_2$ are the sets of 3D points for two images.

In~\cref{tab:cambridge_joined}, we report the experimental results. As on MegaDepth, we achieve state-of-the-art performance. Interestingly, our method and transitive matching estimate translation considerably more accurately than other methods, whereas VGGT is competitive in terms of estimating the orientation. Across all tuple lengths, \ours~achieves the highest or tied highest overall recall, confirming its robustness under extremely sparse conditions.

\subsection{Comparison to Structure-based Localization}
 To compare \ours~against state-of-the-art structure-based approaches, we compare with HLOC~\cite{sarlin2019coarse} on Cambridge Landmarks~\cite{kendall2015posenet} and Aachen Day-Night v1.1~\cite{sattler2018benchmarking, sattler2012image, zhang2021reference}.
 
 \subsubsection{Cambridge Landmarks}
 We test on two versions of the Cambridge Landmarks dataset: one with 5 and one with 10 images retained per scene. Both methods retrieve all available database images during localization. The results in \cref{tab:results_hloc_cambridge_k_5_10} show that our approach outperforms HLOC, being worse on only 5 metrics, and better on the remaining 35 metrics. HLOC performs competitively only on OldHospital, while our method achieves superior results on all other scenes.

\subsubsection{Aachen Day-Night}
For Aachen, we create a 99\% sparsified version of the outdoor dataset where only 67 of 6697 images remain. This makes absolute pose estimation difficult: database images may not be covisible, rendering triangulation infeasible and depths inestimable from query-database correspondences. Another challenge is maintaining robustness to outliers among the $K$ retrieved images. HLOC handles this well, as false image pairs typically yield few correspondences that RANSAC~\cite{fischler1981random} can reject.

\begin{table}[h!]
\scriptsize\centering
\begin{tabular}{l C{2cm} C{2cm}}
\toprule
& \textbf{Day} & \textbf{Night} \\
\cmidrule(lr){2-2}\cmidrule(lr){3-3}
& $(\varepsilon_2,\tilde\varepsilon_3,\varepsilon_4)\!\uparrow$
& $(\varepsilon_2,\tilde\varepsilon_3,\varepsilon_4)\!\uparrow$
 \\
\midrule
HLOC sparse & \phantom{1}\textbf{3.8}, \phantom{1}6.4, 12.5 & \phantom{1}2.6, \phantom{1}\textbf{5.8},  \phantom{1}9.9 \\
\ours~sparse  & \phantom{1}3.5, \phantom{1}\textbf{7.5}, \textbf{22.7} & \phantom{1}\textbf{3.1}, \phantom{1}5.2, \textbf{15.7} \\ %
\midrule
HLOC full & \textbf{89.1}, \textbf{96.1}, \textbf{99.3} & \textbf{74.3}, \textbf{89.0}, \textbf{99.0} \\
\ours~full  & 67.1, 86.2, 95.1 & 58.6, 79.1, 90.1 \\ %
\bottomrule
\end{tabular}
\caption{\textbf{Sparsified Aachen}. Comparison between HLOC and \ours~on Aachen Day-Night v1.1 under 99\% database sparsity, using $K\!=\!3$ retrieval. For reference, we also report results for HLOC and \ours~on the full database with $K\!=\!50$. Note that \ours~is not designed for such a large retrieval setting, although it still functions correctly. \ours~is inherently more sensitive to faulty retrieval, as all residuals and database poses influence both the learning process and the initialization of the 3D point cloud.
}
\label{tab:results_aachen}
\end{table}

In our pipeline, it is crucial that the regressed 3D scene remains within the query camera frustum. As the network is a relatively smooth function over function input (query image coordinates), residuals from outliers must be downweighted to avoid erroneous reconstructions. Our problem addresses this with the robust Cauchy loss, though the setup continues to be inherently difficult. Initializing the scene origin is also challenging, as database cameras may lie in widely separated parts of the map.

Results from this experiment, evaluated on \textit{visuallocalization.net}, are reported in \cref{tab:results_aachen}. At lower thresholds, performance is largely tied between HLOC and \ours. However, at the upper threshold $\varepsilon_4=(10^\circ,5\mathrm{m})$, \ours~has 81.6\% and 58.6\% higher recall at day and night, respectively. One reason for this could be that \ours, unlike HLOC, does not rely on covisibility between database images, enabling localization for star-topology structured data.

\subsection{Ablation Study}
In \cref{tab:ablation}, we modify individual components of our method to analyze their impact. Evidently, bundle adjustment is highly important for accuracy while adding merely 20 milliseconds of computation time. The monocular depth prior is also a crucial component, even though it accounts for 40\% of the total processing time. For this particular dataset, the maximum number of network epochs can be reduced by a factor of 10 without a substantial drop in performance. Interestingly, removing MoGe-2 and limiting training to a maximum of 50 epochs provides a fast alternative when speed is prioritized. Lastly, we tested the DISK~\cite{tyszkiewicz2020disk} descriptor and observed that it yields higher accuracy than SuperPoint~\cite{detone2018superpoint} but at a higher computational cost.

\begin{table}[h!]
\scriptsize\centering
\begin{tabular}{lccc}
\toprule
& time [s]$\downarrow$ & $\varepsilon_R$, $\varepsilon_t\downarrow$ & $\varepsilon_1, \varepsilon_2, \varepsilon_3, \varepsilon_4$ $\uparrow$ \\
\midrule
\ours & 0.55 & \underline{0.37}, \underline{0.45} & \underline{7.7}, \underline{27.3}, \underline{71.0}, \underline{85.0} \\
w/o BA & 0.53 & 4.11, 9.31  & 0.0, \phantom{1}0.3, \phantom{1}7.0, 33.0 \\
w/o MoGe-2 & \underline{0.33} & 0.55, 0.84  & 6.7, 21.0, 54.3, 65.3 \\
50 epochs & 0.41 & 0.39, 0.47 & \underline{7.7}, 25.3, 66.0, 79.3 \\
50 ep. w/o MoGe-2 & \textbf{0.26}  & 0.58, 0.86 & 6.0, 19.3, 52.7, 64.3  \\
\addlinespace[0.5ex]
\hdashline
\addlinespace[0.5ex]
DISK~\cite{tyszkiewicz2020disk} & 0.62 & \textbf{0.31}, \textbf{0.41} & \textbf{8.0, 31.7, 71.3, 87.7} \\
\bottomrule
\end{tabular}
\caption{\textbf{Ablation study} for the $K=2$ case on MegaDepth.
By default, \ours~uses 500 maximum epochs and SuperPoint~\cite{detone2018superpoint}.}
\label{tab:ablation}
\end{table}

\begin{figure}[t]
    \centering
    \includegraphics[width=1.0\linewidth, trim={0 1.38cm 0 1.10cm}, clip]{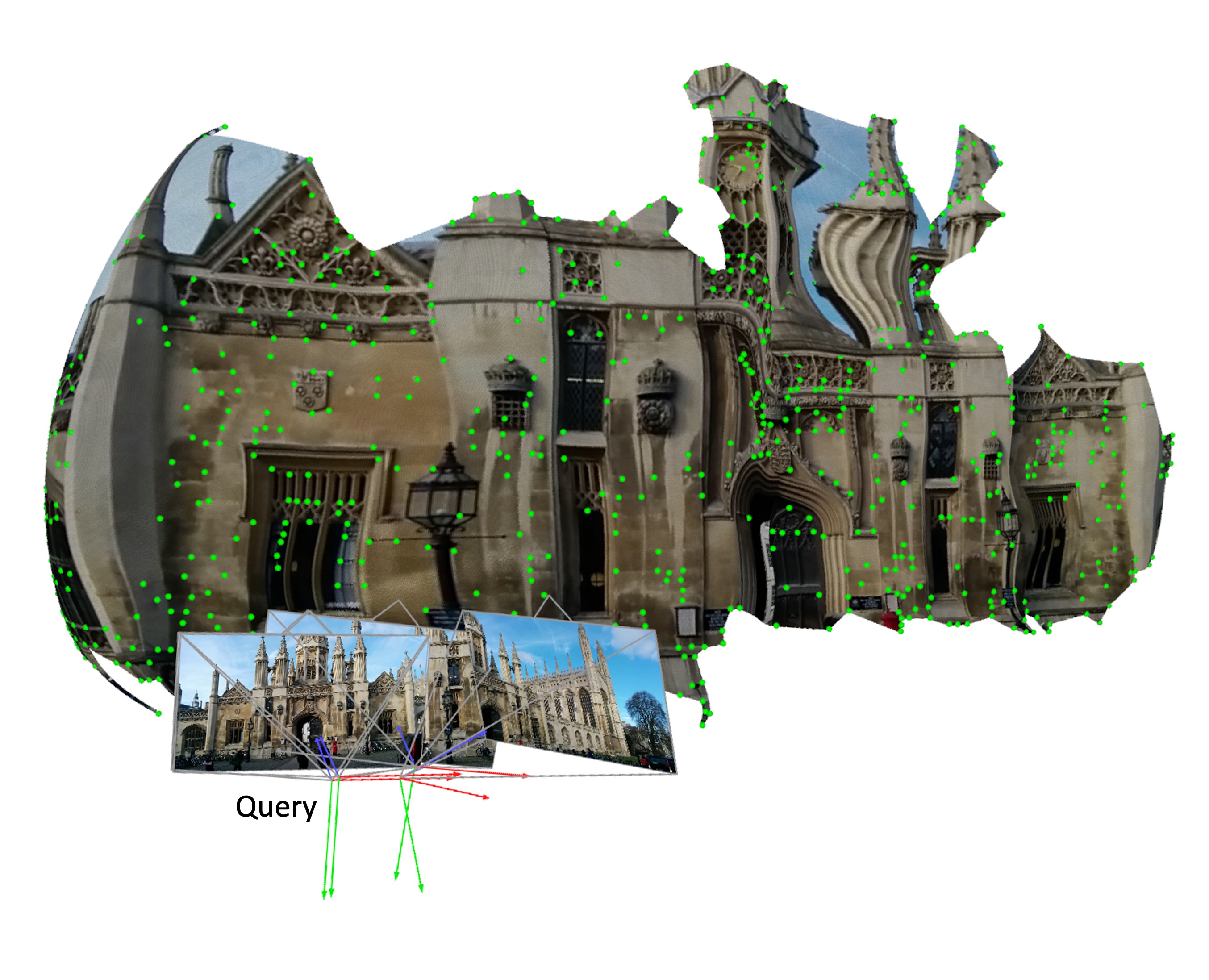}
    \caption{\textbf{Network smoothness on KingsCollege}. A dense reconstruction of KingsCollege from Cambridge Landmarks learned by our network. The green points are the only ones used during training, whereas the rest of the pixels (the concave hull of the query keypoints) lifted to 3D space are \textit{given for free} following the network smoothness. The 3D points here have not been refined with bundle adjustment, so in practice, the locations of the query keypoints are even more precise.}
    \label{fig:smoothness_kc}
\end{figure}

\subsection{Additional Results}
Timings for all methods on Megadepth are presented in \cref{tab:timings_megadepth}. The timings of \ours~include SuperPoint keypoint extraction and description, LightGlue matching, and all parts of our module (\eg, monodepth estimation, training from scratch, pose estimation, and bundle adjustment). As seen, our method is the second slowest, mainly due to the online training. However, the overall runtimes remain of the same order of magnitude (disregarding ACE). We believe that \ours~could be made significantly faster, at least for some datasets, without noticeable performance drops (see \cref{tab:ablation}). Nevertheless, if speed is the primary concern, other methods may be more suitable.

Finally, we demonstrate in \cref{fig:smoothness_kc} that our network is smooth over spatial query coordinates. As seen, even if the network only regresses a sparse set of 3D keypoints, it can learn good 3D locations for the other pixels as well. As expected, the network is best in regions with high keypoint density, whereas on the pillars where almost no keypoints exist, the network is less accurate. For more examples like this, see \cref{suppl:smooth}. For a visualization of how the 3D scene output by \ours~gradually improves over training epochs, see \cref{suppl:3d_scene_prog}.  

\begin{table}[h!]
\scriptsize\centering
\begin{tabular}{lccc}
\toprule
& $K=2$ [s] $\downarrow$ & $K=3$ [s] $\downarrow$ & $K=4$ [s] $\downarrow$ \\
\midrule
Transitive Matching & \underline{0.13} & \underline{0.21} & 0.27 \\
Motion Averaging    & \textbf{0.08}  & \textbf{0.11} & \textbf{0.15} \\
VGGT                & 0.17 & 0.23 & \underline{0.26} \\
Reloc3r             & 0.23 & 0.33  & 0.43 \\
ACE & $\sim$3 & $\sim$3 & $\sim$3 \\
\ours      & 0.55  & 0.63 & 0.73 \\ %
\bottomrule
\end{tabular}
\caption{\textbf{Timings} on MegaDepth for different tuple sizes $K$.}
\label{tab:timings_megadepth}
\end{table}
\section{Conclusion}
\label{sec:conclusion}
This work introduces an intuitive route to absolute pose estimation when facing sparse, low-overlap database images. Namely, regressing 2D-3D correspondences supervised by database reprojection residuals and a monocular-depth prior, followed by P3P-RANSAC and lightweight bundle adjustment. The approach works without a prebuilt 3D map and delivers improvements over existing methods when only a few low-overlapping database images are available.
\ours~remains sensitive to retrieval outliers and bias initialization errors, and is limited by the computational cost of online training.
Promising directions include 
initializing from a pretrained encoder to reduce training time, using extra samples from the query image to regularize the network, analyzing and shaping the loss landscape to mitigate local minima, and tightening robustness under poor retrievals.

\clearpage

\section*{Acknowledgments} This work was supported by the strategic research environment ELLIIT funded by the Swedish government, and the Wallenberg AI, Autonomous Systems and Software Program (WASP) funded by the Knut and Alice Wallenberg Foundation. The computations were enabled by the Berzelius resource provided by the Knut and Alice Wallenberg Foundation at the National Supercomputer Centre.

{
    \small
    \bibliographystyle{ieeenat_fullname}
    \bibliography{paper}
}

\clearpage
\maketitlesupplementary

\appendix
This supplementary material has five parts: \cref{suppl:init} describes the initialization of the last layer's bias and the transformation of the database poses; \cref{sec:indoor_dataset_dense_methods} extends \ours~to dense matching using RoMa~\cite{edstedt2024roma}, introduces and benchmarks track-construction strategies, and reports results on ScanNet; \cref{suppl:robust_scaling} details the robust loss scaling and adaptive scheduling; \cref{suppl:architecture} specifies architecture and training hyperparameters; and \cref{suppl:vis} provides additional visualizations (smoothness examples and 3D scene progression).

\section{Initialization}\label{suppl:init}
As we train our network from scratch for every new query, it is beneficial to have a good initialization for the training to be fast and generalize across many scenes.

\subsection{Initialization the Last Layer's Bias}
Without a specific initialization, the model will predict world coordinates around the origin. This can be a poor starting point as it can lead to slow convergence or even degeneracies with 3D points appearing behind the database images. To solve this, the bias of the last layer is initialized with a simple heuristic. We sample $S$ points on the principal axis in front of each camera to get $\{Y_{ij}\}_{i=1, j=1}^{S, K}$. We then form the median of these $K$ rays giving $\{\tilde Y_{i}\}_{i=1}^{S}$ and then project down each point of $\{\tilde Y_{i}\}_{i=1}^{S}$ to each database image giving $\{\tilde y_{ij}\}_{i=1, j=1}^{S, K}$. Then, the sample that minimizes $
    e_i = \sum_{j=1}^K M_j\left\lVert \tilde y_{ij} - x^s_j\right\rVert_2/M$ %
is chosen as the bias starting solution (recall that $M_j$ and $M$ denote the number of active keypoints per database image and in total, respectively). Here, $x_j^s=\sum_{i=1}^N m_{ij}x_{ij}/M_j$ is the average keypoint in each database image.
The starting solution is then refined with 100 Adam \cite{kingma2014adam} steps.

We found that the location of the initial bias is not critical, provided it lies in front of most map images with some margin. 
To evaluate the bias sensitivity, we add Gaussian noise to it (before the steps in \cref{sec:trans_poses}) and measure the pose accuracy (see \cref{tab:cambridge_joined_sensitivity}). Even if $\sigma=4$ gives about the same accuracy as $\sigma=0$, the runtime of \ours~becomes roughly 10\% longer due to slower convergence.

\begin{table}[h]
\scriptsize\centering
\renewcommand{\thefigure}{\Alph{figure}}
\setlength{\tabcolsep}{4pt}
\renewcommand{\arraystretch}{1.1}
\begin{tabular}{l c c c c}
\toprule
$\sigma$ [m] & 0 & 4 & 8 & 16 \\
\midrule
$(\epsilon_R, \epsilon_t)\downarrow$  & $(0.91, 0.51)$ & $(0.95, 0.51)$ & $(0.95, 0.56)$ & $(0.98, 0.57)$ \\ %
\bottomrule
\end{tabular}
\caption{\small
Median rotation and translation error on Cambridge Landmarks for $K=2$ with Gaussian noise added to the bias.  
}
\label{tab:cambridge_joined_sensitivity}
\end{table}

\subsection{Transforming the Database Poses}\label{sec:trans_poses}
Further normalizing the setup, a rigid transformation is first applied to all database cameras such that the coordinate-wise median of all camera centers is placed at the origin. Secondly, we normalize the scene scale to reduce sensitivity to the relative scale between the learned 3D structure and the camera configuration. In particular, the standard deviation of all network weights (and thus the initial 3D point cloud) may be too small or large relative to the distances between the camera centers and the bias point. To address this, we apply a similarity transform to the camera centers by uniformly scaling them around the bias point \(b \in \mathbb{R}^3\). Let \(s > 0\) denote the scale factor, chosen such that the median camera center (we drop cameras with few matches) attains a fixed distance to \(b\). In homogeneous coordinates, this transformation can be written as
\begin{equation}
H =
\begin{bmatrix}
sI & (1 - s)b \\
0 & 1
\end{bmatrix},
\end{equation}
where \(I\) is the \(3 \times 3\) identity matrix. To maintain consistency under the change of world coordinates, the camera poses are updated by right-multiplying with the inverse of the similarity transform
\begin{equation}
P_i' = P_i H^{-1},\quad i=1,\dots,K
\end{equation}
where $P_i$ are world-to-camera transformations. The inverse transformation is given by
\begin{equation}
H^{-1} =
\begin{bmatrix}
\frac{1}{s}I & \left(1 - \frac{1}{s}\right)b \\
0 & 1
\end{bmatrix}.
\end{equation}
Carrying out the multiplication \(P_i' = P_i H^{-1}\) yields an updated translation component while preserving the rotation (up to a global scale factor). In practice, we keep the rotation matrix fixed and update only the translation as
\begin{equation}
t' = st - (1 - s)R b,
\end{equation}
which is equivalent up to a global scale of the camera coordinates and therefore preserves all image projections.

\section{Dense Matches}\label{sec:indoor_dataset_dense_methods}
In this section, we show that our method can be extended to dense matching methods. Specifically, we discuss how tracks from dense matches can be created and why this step is essential for our method. We use RoMa~\cite{edstedt2024roma} as our dense matching method and demonstrate its performance on the indoor dataset ScanNet~\cite{dai2017scannet}. This section illustrates the applicability of our method rather than aiming for state-of-the-art results. Therefore, we do not change any configuration details compared to our sparse matcher, which is naturally a suboptimal choice.

\subsection{Creating Tracks from Dense Matches}
RoMa is a dense image matching method that samples $N$ matches from a dense warp map~\cite{edstedt2024roma}. RoMa generates matches by warping pixel locations in one image to subpixel locations in another, meaning each correspondence involves one pixel- and one subpixel-level coordinate. As a result, in an asymmetric image setup like ours, not many tracks are usually obtained. Except for some efficiency purposes, this is not critical for our network, since 3D points observed in only one database image do not suffer from depth ambiguity along the projection ray, thanks to the network's spatial smoothness. In other words, if two query keypoints with correspondences in different database images are spatially close, their respective reprojection rays jointly constrain the 3D location, effectively resolving the ambiguity. However, this will not be the case in the bundle adjustment, since the optimization explicitly minimizes reprojection errors per point, and points observed in only one view remain unconstrained along their viewing rays. While each 3D point also has an observation in the query image, this constraint is less reliable because its residual depends on the estimated camera pose.

\subsubsection{Greedy Merging of Nearby Keypoints}\label{sec:naive}
A naive approach for creating tracks is that if query keypoints are closer than some threshold, $\tau_q$, then matches can be merged, giving a track.
From the query keypoints $\{x^q_{ij}\}_{i=1, j=1}^{N, K}$, all pairwise distances can be formed $D^Q \in \mathbb{R}_+^{K\times K\times N \times N}$, where we only care about $D^Q_{ik}, i\neq k$ and note that $D^Q_{ik}=D^Q_{ki}$, and $D^Q_{:,:,j,l} = D^Q_{:,:,l,j}$.

Now, the property of two keypoints being \textit{close} is not \textit{transitive}, meaning that 
\begin{equation}
    D^Q_{ikjl} \leq \tau_q, D^Q_{klmn}\leq \tau_q \nRightarrow D^Q_{ijmn} \leq \tau_q.
\end{equation}
Thus, there is some ambiguity when creating tracks: even if $(i,j)-(k, l)$ and $(k,l)-(m,n)$ should be paired, $(i,j)-(m,n)$ may not. Therefore, we solve the problem sequentially with a greedy approach. Given image pair 1 and 2, we do mutual nearest neighbor on the query distances with threshold $\tau_q=5$px. If there is a match between $(i,j)$ and $(k,l)$ we merge the query keypoints and let the new location be
\begin{equation}
    x^q_{ij} = x^q_{kl} := w x^q_{ij} + (1-w)x^q_{kl}, \quad i < k
\end{equation}
where $w = \frac{\text{current track length}}{\text{current track length} + 1}$ (when comparing image pair 1 and 2, the current track length will always be 1). Then, we continue from all the query keypoints already added (from image pairs 1 and 2 in this case) and compare with query keypoints from image pair 3. Then, we continue until $k=K$ is reached.

\subsubsection{Including Geometric Consistency}
The track construction strategy in \cref{sec:naive} only considers the 2D distance in the query image.
However, for merging two tracks, we can also consider the geometric consistency between the keypoints in the reference images.
For two matches $(i, j)$ and $(k, l)$ where $i < k$, we can measure this consistency using epipolar geometry based on the known poses of the reference images.
The Sampson distance for the reference image keypoints is then
\begin{equation}
    \mathcal{E}(x_{ij}, x_{kl}) = \frac{|x_{kl}^TFx_{ij}|}{\sqrt{\sum_{p=1}^2(Fx_{ij})_p^2+(F^Tx_{kl})_p^2}}.
\end{equation}
where $F$ is the fundamental matrix computed from the reference poses/intrinsics, 
and $(Fx)_p$ denotes the $k$th element of the vector $Fx$. Similarly to the query keypoint distances $D^Q$, we can now form the reference image Sampson distances $D^R\in\mathbb{R}_+^{K\times K\times N \times N}$ with these errors.

To include this information, we simply perform mutual nearest neighbor matching based on the average of the query and Sampson distances (analogous to $\frac{D^Q+D^R}{2}$). However, for each query keypoint, the number of corresponding database keypoints equals the length of the track. Thus, we let the Sampson distance be the average distance between the putative match to be added and all database keypoints already in the track.

\subsubsection{Benchmarking Dense Track Creation Methods}

In the experiments presented in \cref{tab:ablation_dense_tracks}, each track creation method is tested on the MegaDepth 300-sample test set, as in the main paper. Since images have small overlap and to make runtimes faster, $N=1000$ RoMa-matches are sampled for each image pair.
We see that creating longer tracks is slightly advantageous, regardless of whether the greedy method or the Sampson error-based method is used. 
As a reference, we also include the results of our sparse matcher, LightGlue, used in the main paper.

\begin{table*}[t]
\scriptsize\centering
\setlength{\tabcolsep}{4pt}
\renewcommand{\arraystretch}{1.1}
\begin{tabular}{l cc cc cc}
\toprule
& \multicolumn{2}{c}{$K=2$} & \multicolumn{2}{c}{$K=3$} & \multicolumn{2}{c}{$K=4$} \\
\cmidrule(lr){2-3}\cmidrule(lr){4-5}\cmidrule(lr){6-7}
Method
& $(\varepsilon_R,\varepsilon_t)\!\downarrow$
& $(\varepsilon_1,\varepsilon_2,\varepsilon_3,\varepsilon_4)\!\uparrow$
& $(\varepsilon_R,\varepsilon_t)\!\downarrow$
& $(\varepsilon_1,\varepsilon_2,\varepsilon_3,\varepsilon_4)\!\uparrow$
& $(\varepsilon_R,\varepsilon_t)\!\downarrow$
& $(\varepsilon_1,\varepsilon_2,\varepsilon_3,\varepsilon_4)\!\uparrow$ \\
\midrule
Only two-view tracks 
& 0.26, 0.33 & 14.3, 40.3, \underline{74.3}, \underline{85.0}
& \underline{0.15}, 0.26 & 15.0, 46.7, 88.7, \underline{91.7}
& \textbf{0.14}, \textbf{0.21} & \textbf{16.3}, 56.7, \textbf{92.3}, \textbf{96.0} \\ %
Greedy merging 
& \underline{0.24}, \textbf{0.30} & \underline{16.0}, \underline{41.3}, \textbf{74.7}, \textbf{85.7}
& \underline{0.15}, \underline{0.24} & \underline{15.7}, \textbf{51.7}, \underline{89.0}, 91.3 
& \textbf{0.14}, \textbf{0.21} & \underline{16.0}, \textbf{59.7}, \textbf{92.3}, \underline{95.7} \\ %
~\rotatebox[origin=c]{180}{$\Lsh$} with Sampson error 
& \textbf{0.23}, \underline{0.31} & \textbf{16.3}, \textbf{42.0}, 74.0, 84.7
& \textbf{0.14}, \textbf{0.23} & \textbf{18.0}, \underline{51.3}, \textbf{90.0}, \textbf{92.7}
& \underline{0.15}, \textbf{0.21} & 14.7, \underline{59.3}, \underline{91.7}, \underline{95.7} \\ %
\midrule
LightGlue
& 0.37, 0.45 & \phantom{1}7.7, 27.3, 71.0, 85.0
& 0.21, 0.30 & \phantom{1}9.3, 42.3, 85.3, 94.0
& 0.15, 0.21 & 13.3, 55.3, 94.0, 97.7 \\  %
\bottomrule
\end{tabular}
\caption{\textbf{Results on MegaDepth for $K=2,3,4$}. Metrics are median rotation/translation errors $(\varepsilon_R,\varepsilon_t)$ and recall $(\varepsilon_1$–$\varepsilon_4)$.}
\label{tab:ablation_dense_tracks}
\end{table*}

\subsection{Experiments on ScanNet}\label{sec:exp_scannet}
We test RoMa on the indoor dataset ScanNet using the greedy track creation method using the Sampson errors, and $N=1000$ sampled correspondences. Exactly the same configuration settings as for our sparse matcher is used. The results are shown in~\cref{tab:scannet_joined}. Among all methods, VGGT performs best, followed by Reloc3r and then \ours.

This experiment demonstrates that, given dense matches, our pipeline improves upon transitive matching and motion averaging, which have previously been the most natural feature matching-based approaches to this problem. Nevertheless, feed-forward and pose-regression methods perform better in this indoor setting. To obtain better results with RoMa on ScanNet, the network architecture and configuration settings likely should be adapted to this new scenario. Specifically, the robust threshold used in the Cauchy loss strongly depends on the dataset.

\begin{table*}[t]
\scriptsize\centering
\setlength{\tabcolsep}{4pt}
\renewcommand{\arraystretch}{1.1}
\begin{tabular}{l cc cc cc}
\toprule
& \multicolumn{2}{c}{$K=2$} & \multicolumn{2}{c}{$K=3$} & \multicolumn{2}{c}{$K=4$} \\
\cmidrule(lr){2-3}\cmidrule(lr){4-5}\cmidrule(lr){6-7}
Method
& $(\varepsilon_R,\varepsilon_t)\!\downarrow$
& $(\varepsilon_1,\varepsilon_2,\varepsilon_3,\varepsilon_4)\!\uparrow$
& $(\varepsilon_R,\varepsilon_t)\!\downarrow$
& $(\varepsilon_1,\varepsilon_2,\varepsilon_3,\varepsilon_4)\!\uparrow$
& $(\varepsilon_R,\varepsilon_t)\!\downarrow$
& $(\varepsilon_1,\varepsilon_2,\varepsilon_3,\varepsilon_4)\!\uparrow$ \\
\midrule
Transitive Matching
& 119.65, 2.89 & \phantom{1}4.0, 13.0, 24.0, 28.3
& \phantom{1}2.67, \underline{0.11} & 16.7, 37.0, 65.7, \phantom{1}74.0
& \phantom{1}2.24, 0.10 & 18.0, 43.7, 70.3, 79.3 \\
Motion Averaging
& \phantom{1}\phantom{1}1.56, \underline{0.11} & \underline{20.3}, 57.7, 83.3, 90.3
& \phantom{1}1.42, \underline{0.11} & 17.7, 53.3, 80.0, \phantom{1}92.7
& \phantom{1}1.95, 0.36 & \phantom{1}9.3, 32.0, 67.3, 84.3 \\
VGGT
& \phantom{1}\phantom{1}\textbf{1.09}, \textbf{0.08} & \textbf{31.3}, \textbf{70.3}, \textbf{95.7}, \textbf{98.7}
& \phantom{1}\textbf{1.12}, \textbf{0.07} & \textbf{30.0}, \textbf{80.0}, \textbf{96.0}, \textbf{100.0}
& \phantom{1}\textbf{1.18}, \textbf{0.07} & \textbf{31.3}, \textbf{76.0}, \textbf{98.3}, \underline{98.7} \\
Reloc3r
& \phantom{1}\phantom{1}\underline{1.41}, \textbf{0.08} & 19.3, \underline{67.3}, \underline{94.7}, \underline{98.3}
& \phantom{1}\underline{1.54}, \textbf{0.07} & 19.0, \underline{62.0}, \underline{93.7}, \phantom{1}\underline{98.7}
& \phantom{1}1.60, 0.10 & 10.7, 56.3, \underline{95.0}, \textbf{99.0} \\
ACE
& \phantom{1}11.80, 1.25 & \phantom{1}0.0, \phantom{1}1.3, 13.3, 33.3
& 12.50, 0.84 & \phantom{1}0.0, \phantom{1}1.0, 13.7, \phantom{1}39.0
& 17.52, 1.07 & \phantom{1}0.3, \phantom{1}1.7, 11.3, 30.7 \\
\ours~(with RoMa)
& \phantom{1}\phantom{1}1.56, \textbf{0.08} & 18.0, 57.3, 90.0, 96.0 
& \phantom{1}1.58, \textbf{0.07} & \underline{26.3}, 59.3, 92.0, \phantom{1}95.3 
& \phantom{1}\underline{1.54}, \underline{0.07} & \underline{25.0}, \underline{60.7}, 92.3, 98.0 \\ %
\bottomrule
\end{tabular}
\caption{\textbf{Results on ScanNet for $K=2,3,4$}. Metrics are median rotation/translation errors $(\varepsilon_R,\varepsilon_t)$ and recall $(\varepsilon_1$–$\varepsilon_4)$.}
\label{tab:scannet_joined}
\end{table*}

\section{Robust Loss Scaling}\label{suppl:robust_scaling}
We use $s$ instead of $s^2$ in the Cauchy loss (see \cref{eq:cauchy}) so that the maximum of the derivative becomes 1, independent of $s$, attained at $r=s$. This follows from the fact that with $\rho(r)=s\ln\left(1+\frac{r^2}{s^2}\right)$ we get
\begin{align}
    \rho^\prime(r) &= \frac{2rs}{r^2+s^2},\quad \rho^{\prime\prime}(r) = \frac{2s(s^2-r^2)}{(r^2+s^2)^2}. %
\end{align}
We find the stationary point of $\rho^\prime(r)$ by setting $\rho^{\prime\prime}(r)=0$ and obtain $r^2=s^2\iff r=\pm s$ with only $r=s$ being interesting since $r\geq 0, s>0$. This is a maximum since $\rho^{\prime\prime}(r) = \frac{2s(s^2-r^2)}{(r^2+s^2)^2} > 0$ for $r<s$ and $< 0$ for $r>s$.
The value at the maximum is indeed 1 since $\rho^\prime(s) = \frac{2s^2}{s^2+s^2} = 1$. 
This is beneficial if the value of $s$ is changed during training since no unintentional scaling of the gradient step length is introduced.

\subsection{Graduated Non-Convexity}
The parameter $s$ controls how robust the objective is (as $s$ increases, so does the influence of large errors). Thus, it makes sense, as suggested by \citeauthor{brachmann2023ace}~\cite{brachmann2023ace}, to have $s$ larger in the beginning when all errors are large and the outliers are hard to spot, and successively decrease it as the training progresses.
Since we do not know the network convergence rate a priori, we adapt the Cauchy scale $s$ online from the current reprojection errors. Every 10 epochs, we empirically set:
\begin{align}
    s = \alpha(&w\cdot\mathrm{median}\left\{r_k^c\right\}+\nonumber\\&(1-w)\cdot\mathrm{mean}\left\{r_k^c:  r_k^c < \tau\right\}),
\end{align}
where $\tau=\frac{\sqrt{H^2+W^2}}{f}$ is the image diagonal in coordinates normalized by the focal length, and $\alpha=w=0.7$.
The training is stopped either when $s$ is small enough ($s<\frac{7}{f}$), when no improvements are made, or when a fixed number of epochs is reached (500 epochs). For the depth loss, we set $s$ to be $s_\mathrm{depth} = \max(5s, 50/f)$ only to guide coarsely, whereas it is set to $1/f$ in the bundle adjustment, solely refining the pose on the inlier set.

\section{Architecture Details}\label{suppl:architecture}
Here, we start by detailing hyperparameters and network details in \ours. For a full enumeration of all choices, we refer to the code. We use the same hyperparameters for all datasets and tuple lengths. Our settings are the following:
\begin{itemize}
    \item \textbf{Max epochs}: 500
    \item \textbf{Learning rate}: We start with 5e-3 and gradually lower to 1e-5 with step learning rate scheduler with $\gamma=0.3$. We do a step after the first 50 epochs, and then check every 50th epoch if the mean recall for thresholds $[1, 2, 5, 10, 25, 50]$ has not increased, then a step is taken.
    \item \textbf{Early stopping}: We do early stopping if one of the following criterion are met
    \begin{itemize}
        \item \textbf{No improvement}: The end learning rate has been reached.
        \item \textbf{Residuals are low enough}: $s < \frac{7}{f}$ ($f$ is the focal length).
        \item \textbf{Max time hit}: The max epochs have been reached.
    \end{itemize}
    \item \textbf{Optimizer}: Adam~\cite{kingma2014adam}
    \item \textbf{MLP details}
    \begin{itemize}
        \item Seven layers
        \item Input dim: 22 ($2(5\cdot2 + 1)$ where we use five frequencies of sinus-cosinus pairs for each $x,y$ dim concatenated with the raw normalized coordinates)
        \item \textbf{Hidden dim}: 512
        \item \textbf{Block structure}: Linear (with bias), LayerNorm, GELU.
    \end{itemize}
    \item \textbf{Matching details}: (for sparse method)
    \begin{itemize}
        \item \textbf{Number of keypoints}: 2048
        \item \textbf{Detector and descriptor}: SuperPoint~\cite{detone2018superpoint}
        \item \textbf{Matcher}: LightGlue~\cite{lindenberger2023lightglue} (with no point pruning or early stopping)
    \end{itemize}
    \item \textbf{Robustness}
    \begin{itemize}
        \item We use PoseLib's~\cite{PoseLib} robust absolute pose estimator with a 16 pixel threshold.
        \item In our network loss, we start with $s=\frac{100}{f}$ for the reprojection loss and $s=\frac{500}{f}$. for the depth loss ($f$ is the focal length)
    \end{itemize}
    \item \textbf{Implementation}: The code is implemented in PyTorch~\cite{paszke2019pytorch} with GPU acceleration.
\end{itemize}
To get an initial idea of good hyperparameter settings, we used the HPO library NePS on the training set of MegaDepth for all tuple lengths separately~\cite{Stoll_Neural_Pipeline_Search_2023}. Then, we picked the final setting configuration based on what worked for all tuple lengths and checked that this gave good results on the other datasets as well.

\section{Further Visualizations}\label{suppl:vis}
In this section, we provide additional visualizations.

\subsection{Additional Smoothness Examples}\label{suppl:smooth}
\begin{figure*}[t]
    \centering
    \includegraphics[width=0.9\textwidth, trim={0 3.0cm 0 4.5cm}, clip]{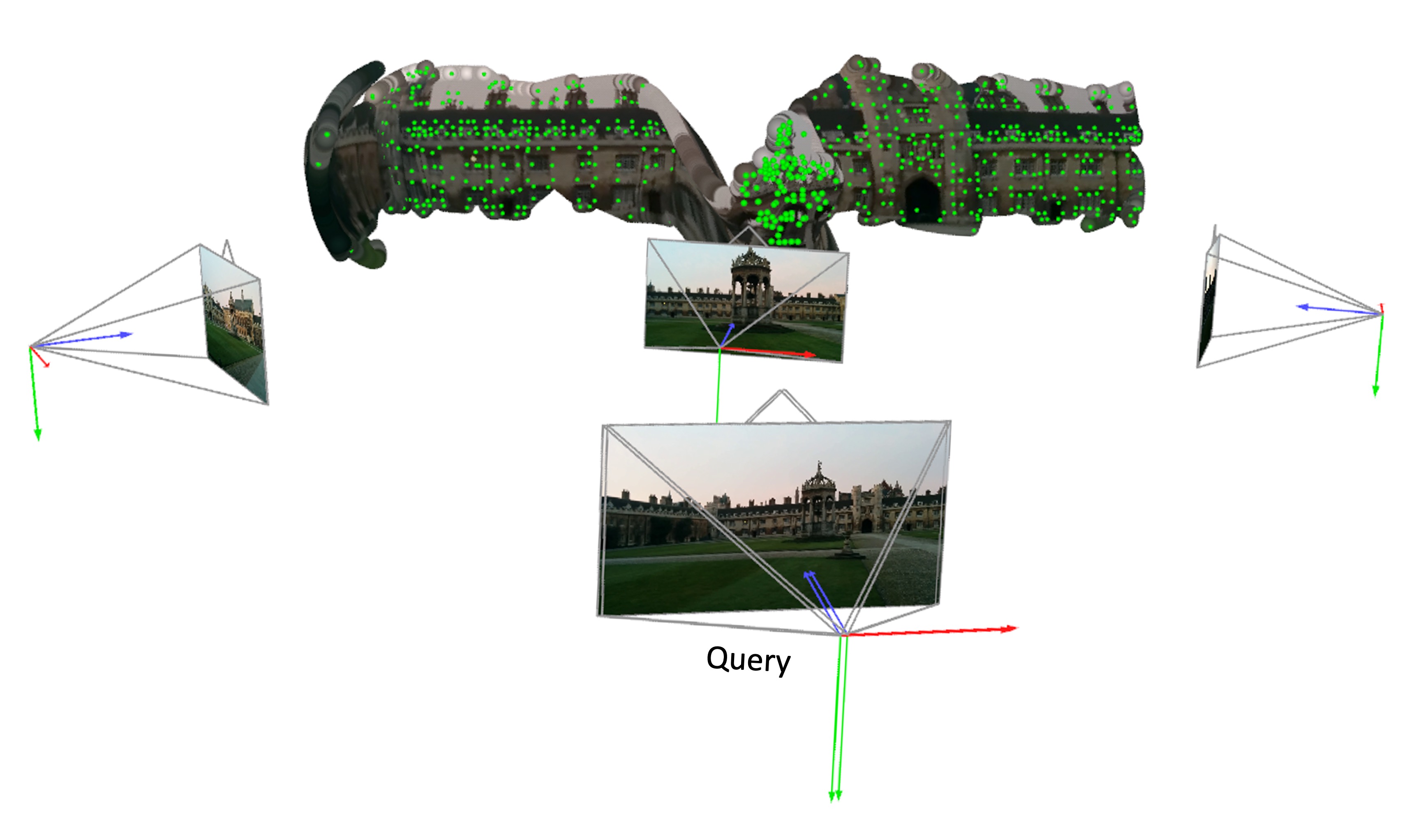}
    \caption{\textbf{Network smoothness on GreatCourt}. A dense reconstruction of GreatCourt from Cambridge Landmarks learned by our network. The green points are the only ones used during training, whereas the rest of the pixels (the concave hull of the query keypoints) lifted to 3D space are \textit{given for free} following the network smoothness. The 3D points here have not been refined with bundle adjustment, so in practice, the locations of the query keypoints are even more precise.}
    \label{fig:smooth_gc}
\end{figure*}

\begin{figure*}[t]
    \centering
    \includegraphics[width=0.9\textwidth, trim={0 3.0cm 0 6.00cm}, clip]{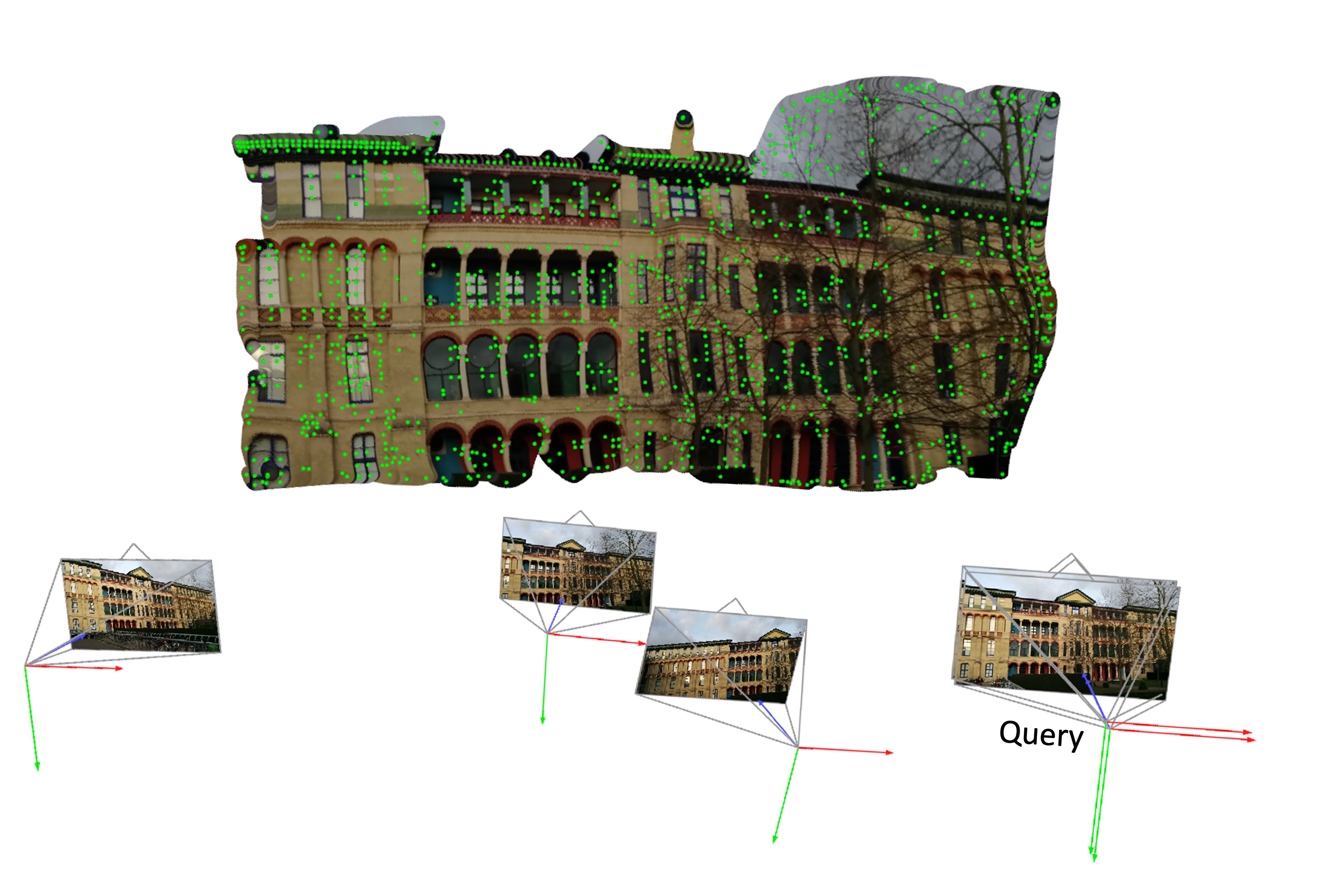}
    \caption{\textbf{Network smoothness on OldHospital}. A dense reconstruction of OldHospital from Cambridge Landmarks learned by our network. The green points are the only ones used during training, whereas the rest of the pixels (the concave hull of the query keypoints) lifted to 3D space are \textit{given for free} following the network smoothness. The 3D points here have not been refined with bundle adjustment, so in practice, the locations of the query keypoints are even more precise.}
    \label{fig:smooth_oh}
\end{figure*}

In \cref{fig:smooth_gc,fig:smooth_oh} we show two additional cases of how our network learns smoothness. The \cref{fig:smooth_gc} example shows that even though the orientation of the database cameras differs a lot, the network still learns an accurate smooth representation of the full 3D scene. Interestingly, the network learns a smooth map from the query image pixels on the fountain to the buildings behind it. The example in \cref{fig:smooth_oh} is much easier, but it demonstrates how accurate lines, details, and surfaces we obtain on the facade, even though we have no explicit supervision there.


\subsection{3D Scene Progression}\label{suppl:3d_scene_prog}
\begin{figure*}[t]
    \centering
    \includegraphics[width=1.0\textwidth, trim={0 0cm 0 2.5cm}, clip]{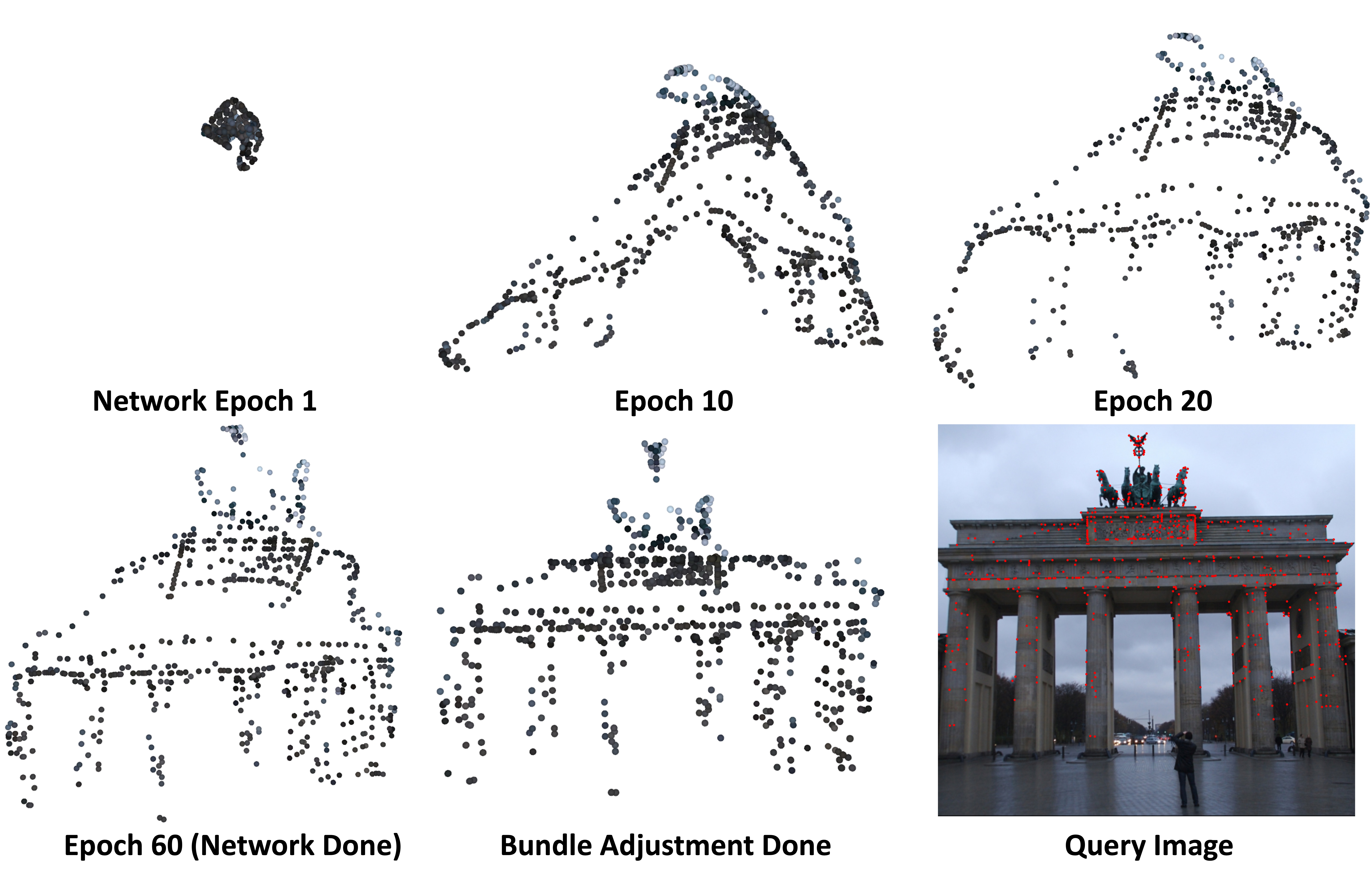}
    \caption{\textbf{Point cloud evolution}. The regressed 3D point cloud gradually improves over training epochs. Starting from a random initialization, the network quickly captures the coarse structure of the gate after 10 epochs and progressively refines it until convergence at 60 epochs. The final bundle adjustment further sharpens the reconstruction, yielding a realistic and geometrically consistent outline. In the bottom right corner, we show the query image along with the matched query keypoints, all of which have a corresponding 3D point.}
    \label{fig:3d_scene_prog}
\end{figure*}

The longer our network trains, the more accurate the regressed 3D model typically becomes. We visualize in \cref{fig:3d_scene_prog} the progression of the 3D point cloud during the network epochs, after the training is finished, and after the bundle adjustment is completed. As can be seen, the scene is initially a random blob. After only 10 epochs, a rough shape of the gate starts to emerge. It is then increasingly refined until the network reaches 60 epochs and the stop criterion is met. Already then, we can see what type of object is represented. However, after the bundle adjustment, the representation is further refined, giving a realistic-looking outline. 

\end{document}